%% file: neurips_2026.tex
\documentclass{article}

\PassOptionsToPackage{numbers}{natbib}

\usepackage[preprint]{neurips_2026}

\usepackage[utf8]{inputenc} 
\usepackage[T1]{fontenc}    
\usepackage{hyperref}       
\usepackage{url}            
\usepackage{booktabs}       
\usepackage{amsfonts}       
\usepackage{nicefrac}       
\usepackage{microtype}      
\usepackage{xcolor}         
\usepackage{longtable}

\usepackage{tabularx}
\newcolumntype{L}{>{\raggedright\arraybackslash}X}
\usepackage{amsmath}
\usepackage{graphicx}
\usepackage{hyperref}
\usepackage{cleveref}
\usepackage{multirow}

\title{Stepwise Benchmarking on Real-World,\\ Data-Scarce Groundwater Problems}

\author{
    Julia Pelzer$^{1}$,
    Serge Kotchourko$^{1}$,
    Amin Totounferoush$^{1,2}$,
    Miriam Schulte$^{1}$\\
    {\small $^{1}$ Institute for Parallel and Distributed Systems (IPVS),}\\
    {\small University of Stuttgart, Stuttgart}\\
    {\small $^{2}$ International Computer Science Institute (ICSI),}\\
    {\small University of California, Berkeley}\\
    {\small\texttt{\{julia.pelzer, serge.kotchourko, amin.totounferoush,}}\\
    {\small\texttt{miriam.schulte\}@ipvs.uni-stuttgart.de}}
}

\begin{document}

\maketitle

\begin{abstract}
In scientific machine learning, we use benchmarks to compare models across a variety of physical systems, but we lack methods to reliably assess their scalability to real-world applications.
We present a stepwise benchmark that keeps the underlying physics fixed while increasing complexity and spatial extent under realistic, increasing constraints of data scarcity.
We apply this concept to 2D subsurface heat transport with interacting open-loop geothermal heat pumps, where long-range advection, heterogeneous subsurface properties, and large spatial domains are characteristic of real applications.
The benchmark consists of three steps of training data, ranging from isolated heat pumps up to thousands of interacting pumps in deployment scenarios. 
As an additional challenge case, trained models are applied to an unseen metropolitan-scale domain.
We provide a common evaluation protocol and leaderboard, problem-specific metrics, training and test data, and baselines. Several established architectures fail to predict the source-induced temperature perturbations already in the early steps. ConvNeXt performs reasonably well on the first two steps, while training a problem-specific LGCNN demonstrates that the later benchmark steps are generally feasible. The results show that computational scalability becomes a major constraint when applying scientific machine learning models to large spatial domains.
The benchmark complements existing model-comparison suites by addressing the gap between advances in generalizable ML methods for PDE-based applications and their application to real-world challenges.
\end{abstract}

\input{01_introduction}

\input{02_related_works}
\input{03_method}

\input{04_experiments}
\input{05_conclusion}
\newpage

\section*{Acknowledgments}
The work is based on simulations run by F.~Böttcher from the City of Munich, as presented in the related paper "Data-Scarce Modeling of Groundwater Heat Pumps: A Stepwise Benchmarking Dataset -- From Single Heat Sources to Urban-Scale Systems" that is accepted in the data-overlay Journal of Data- and Knowledge-integrated Simulation Science.

This project is funded by Deutsche Forschungsgemeinschaft (DFG, German Research Foundation) under Germany's Excellence Strategy - EXC 2075 – 390740016. We acknowledge the support of the Stuttgart Center for Simulation Science (SimTech).
The authors gratefully acknowledge the computing time provided on the high-performance computer HoreKa by the National High-Performance Computing Center at KIT (NHR@KIT). This center is jointly supported by the Federal Ministry of Research, Technology and Space and the Ministry of Science, Research and the Arts of Baden-Württemberg, as part of the National High-Performance Computing (NHR) joint funding program. HoreKa is partly funded by the German Research Foundation (DFG).

\bibliographystyle{alpha}
\bibliography{lib}

\newpage

\appendix
\input{appendix}

\end{document}

%% file: 01_introduction.tex
\section{Introduction}

Benchmarks in scientific machine learning (SciML) provide an important basis for method development and decision making in real applications by comparing models and guiding model selection for practitioners. Existing suites cover a broad range of physical systems and provide standardized settings for evaluating accuracy and computational cost. However, they provide little insight into how model performance changes 
as problem complexity increases from a textbook problem toward the real-world counterpart. 

\paragraph{From different problems to increasing complexity.}
PDEBench, The Well, and related suites \citep{pdebench,ohana2024the} cover a wide range of PDEs and physical settings. This breadth is valuable for comparing model architectures and studying generalization across different problems, with difficulty varying through the underlying physical system. Test data are commonly sampled from the same distribution as the training data, with limited evaluation of extrapolation, even though extrapolation is often relevant to deployment. These design choices are well-suited to their goals but offer fewer opportunities to study how performance changes as complexity and spatial scale increase within a specific application.

\paragraph{A ladder instead of a catalog.} 
We propose a complementary benchmark design that keeps the physical system fixed while progressively increasing its complexity towards a realistic deployment case.
Three steps increase the number of interacting sources, the strength of their coupling, and the domain size, while the amount of available training data \emph{decreases} as simulations become more expensive.
The additional Step~3b uses an unseen, metropolitan-scale domain to test generalization.
This allows the transition from simplified settings to a deployment-scale problem to be evaluated directly.
The benchmark is designed to evaluate the realistic, combined challenges of increasing physical complexity, spatial scale, and data scarcity, rather than to quantify their effects independently; controlled experiments would be required to isolate individual contributions. 
The benchmark includes a training and evaluation protocol, a combination of general ML and problem-specific metrics, and a leaderboard based on held-out test labels to ensure fairness.

\paragraph{Subsurface heat transport as the testbed.}
We instantiate the ladder for 2D subsurface temperature prediction around seasonally operated open-loop geothermal heat pumps.
Groundwater transport is slow but strongly advection-dominated, 
resulting in long-range thermal plumes and nonlinear interactions between different pumps.
Hence, increasing the number of pumps increases the complexity and size of the same physical problem without changing the governing equations.
The spatial domain grows from individual pump settings to a metropolitan-scale region, while the input subsurface properties are extracted from regional data and therefore cannot be synthesized without limit.
Problem-specific error metrics are derived from regulatory thresholds and measurement-device accuracies. 
Learned surrogates for single plumes under simpler homogeneous and heterogeneous conditions already exist \citep{leiteritz22,davis23,pelzer24}, providing a solvable starting point for the benchmark.

\paragraph{Benchmarking steps and baseline results.} 
We provide a common evaluation protocol, problem-specific metrics, and baselines for each step.
Step~1 tests long-range transport from a single source, while Step~2 introduces interacting sources and a smaller dataset. Step~3 extends this progression to many interacting sources and extreme data scarcity, and 3b to an unseen metropolitan-scale domain. 
The benchmark thus provides a setting to study how predictive performance and computational feasibility change as a fixed physical problem approaches realistic deployment conditions.
Most current architectures fail already in Step~1 by predicting near-constant temperature fields, with U-Net-based and problem-specific architectures being exceptions. ConvNeXt continues to predict realistic values near pumps in Step~2, but encounters memory limitations at larger scales. The problem-specific LGCNN successfully predicts the plume structure across all steps, demonstrating that the benchmark tasks are learnable in practice.

\paragraph{Research questions}\label{sec:questions}
\begin{itemize}
\setlength{\itemsep}{1pt}\setlength{\parskip}{0pt}\setlength{\topsep}{0pt}
  \item[Q1] Can current surrogates learn long-range, single-source heat transport in heterogeneous media? (Step~1; addressed here.)
  \item[Q2] How does performance change as interaction complexity rises under a simultaneously shrinking data budget? (Step~2; investigated, but not conclusively answered.)
  \item[Q3] Can methods scale up further (Step 3) and even extrapolate to an unseen, deployment-scale domain (Step~3b)? (investigated, but not conclusively answered.) 
  \item[Q4] Which evaluation metrics reflect deployment readiness? (All steps; addressed here.)
\end{itemize}

\paragraph{Contributions}
\begin{itemize}
\setlength{\itemsep}{1pt}\setlength{\parskip}{0pt}\setlength{\topsep}{0pt}
  \item[C1] A benchmark design in which difficulty is stepwise increased within a fixed physical system along a monotone ladder toward a real deployment case, rather than across governing equations, bridging the gap from textbook tasks to deployment problems.
  \item[C2] Three released steps, plus a test-only challenge case on an unseen metropolitan-scale domain (Step~3b) that scores extrapolation rather than interpolation.
  \item[C2] Three released steps, plus a test-only challenge case on an unseen metropolitan-scale domain (Step~3b) that scores extrapolation rather than interpolation.
  \item[C3] Interpretable, problem-specific metrics tied to the decisions the surrogate is built to inform.
  \item[C4] A first baseline study, including a hybrid physics-informed model, establishing that the lower steps are learnable and locating the current frontier. Steps~3-3b are released as a currently open challenge for general methods.
  \item[C5] \href{https://darus.uni-stuttgart.de/dataverse/heat_pumps_stepwise_benchmarking}{Public data}, \href{https://github.com/JuliaPelzer/Stepwise-Benchmarking-HPs}{a code starter kit} including data loading, training, and metric evaluation, and a public leaderboard with automatic evaluation on hidden test labels.
\end{itemize}

%% file: 02_related_works.tex
\section{Related work}

\paragraph{Multi-equation benchmark suites.}
SciML benchmarks typically focus on breadth, covering many different governing equations. 
PDEBench \citep{pdebench}, for example, includes a wide range of time-dependent PDEs, such as advection, Burgers', Darcy flow, and Navier-Stokes, along with standard baselines and a common evaluation pipeline. 
PDEArena \citep{gupta2022pdearena} provides a framework for multi-GPU training and comparing U-Net, ResNet, and Fourier neural operator architectures on fluid mechanics problems.
APEBench \citep{koehler2024apebench} covers 46 PDE dynamics in 1D-3D on periodic domains and focuses on autoregressive rollout performance and temporal generalization.
The Well \citep{ohana2024the} scales the same idea to a large multi-domain collection spanning biological, fluid, and astrophysical systems.
These benchmark suites enable systematic comparisons of SciML models and provide a useful basis for training and evaluation. However, they typically vary the physical system rather than progressively increasing the difficulty of a single problem, rely on large or procedurally generated, hence unlimited,  datasets, use regular or periodic domains, and evaluate models on test data drawn from the same distribution as the training data.
 
\paragraph{Application-anchored datasets.} 
A second line focuses on individual engineering and scientific applications at realistic fidelity. AirfRANS \citep{bonnet2022airfrans} provides steady-state RANS solutions around airfoils across Reynolds numbers and angles of attack, including extrapolation to unseen parameters. LagrangeBench \citep{toshev2024lagrangebench} benchmarks Lagrangian models across several fluid problems using physics-relevant metrics such as kinetic-energy error and Sinkhorn distance. MatBench \citep{dunn2020benchmarking} comprises 13 tasks for predicting diverse inorganic-material properties from composition and crystal structure, while TIDE \citep{dai2026tide} provides a $256^3$ DNS benchmark for 3D turbulence with controlled variation across eight physical axes and physics-based fidelity metrics. These benchmarks incorporate realistic applications and expert-designed evaluation criteria, but do not provide an \emph{ordered} progression of difficulty.

\paragraph{What is missing.}
We are not aware of a SciML benchmark that follows a single physical system through an ordered sequence of increasing structural complexity, from simple settings to a deployment-scale problem.
Such a benchmark should reduce the data budget as sample generation becomes more expensive and end with an unseen domain at deployment scale. This allows the transition from textbook problems to realistic deployment to be measured directly rather than assumed.

%% file: 03_method.tex
\section{Benchmark design and datasets}

\begin{figure}[!htbp]
    \centering
    \includegraphics[width=\linewidth]{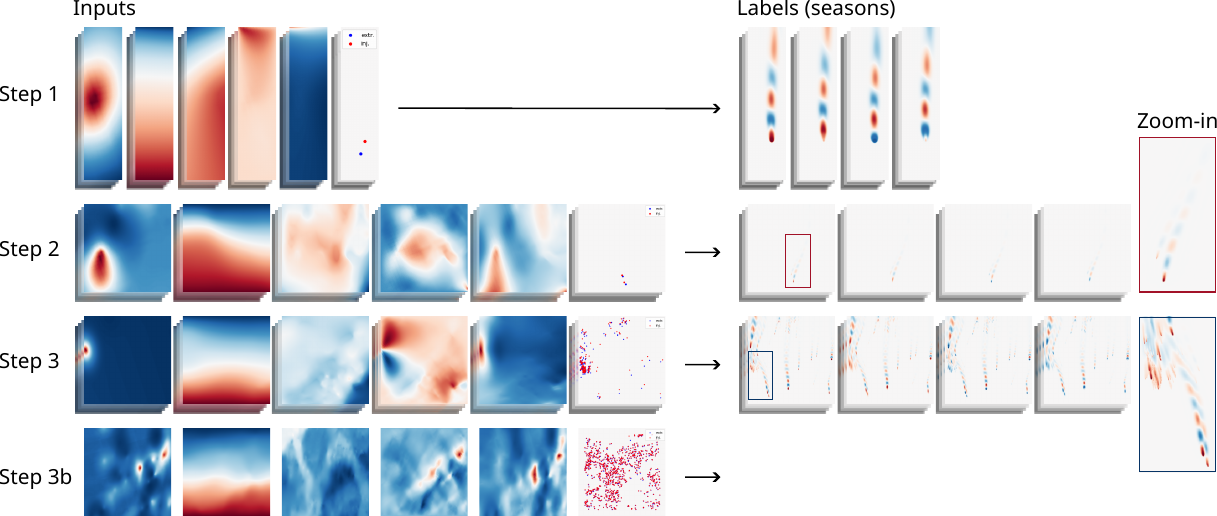}
    \caption{3+1 steps of increasingly difficult benchmark datasets from top to bottom. Left to right: inputs of hydraulic conductivity, hydraulic head, aquifer thickness, Darcy velocity in x- and y-direction, 2D embedded flow rates of heat pumps, and labels of seasonal temperature fields at quasi steady state after ten years, starting with summer. Zooms into season 1 of Step~2 and~3 are framed in red and blue.}
    \label{fig:datasets}
\end{figure}

The \textbf{prediction task} is to model the time-dependent temperature field in the shallow, heterogeneous subsurface under many interacting heat pumps.
Our \textbf{benchmark's goal} is to measure not only accuracy but also the scaling behavior of dense spatiotemporal regression models for 2D advection-diffusion problems under extreme conditions, as would occur in a real application.
The benchmark is organized into three steps (\Cref{fig:datasets}) that increase interaction complexity, spatial extent, and data scarcity. An additional benchmarking Step~3b is designed solely to test spatial-size extrapolation to a larger metropolitan region without retraining and thus consists entirely of test data. 

Since we only test the annually repeating seasonal snapshots, each step can be modeled using either an autoregressive or a steady-state approach, potentially using interim subsurface fields retrievable from the provided training or raw data, as desired.

\subsection{Problem definition} 
In shallow aquifers, open-loop geothermal heat pumps operate by extracting groundwater from the subsurface through an extraction well and using the energy to heat or cool a building via a heat exchanger, depending on the season. The heated/cooled water is reinjected into the groundwater through an injection well, forming a plume of heated/cooled water downstream of the well.

The heat plumes of upstream heat pumps can affect the efficiency of downstream heat pumps when they are installed within the plume (which should be avoided), and wells can influence the subsurface velocity field, thereby altering the paths that heat plumes take.
Thus, the temperature fields incorporating these interacting plumes need to be modeled for later use in optimizing their positioning.

Subsurface input data is extracted from real maps of the Munich region, Germany, whereas labels require long, high-fidelity simulations with Feflow~\cite{feflow}. More in \Cref{app:data_gen}.

\subsection{Benchmark steps and data}
Each of the three steps increases the difficulty and spatial extent of interactions while strongly decreasing the dataset size; see \Cref{tab:steps} and \Cref{fig:datasets}.
Within each step, the data points vary in the physical parameters and their spatial distribution, pump placements, and flow rates.
The steps start with a large dataset of isolated, single heat pumps in heterogeneous subsurface fields to learn the base transport pattern.
Step 2 adds a second source, making plume interaction the central challenge while reducing the dataset size to about a third.
Step 3 moves to realistic deployment plans with many pumps (>80) and only a small number of expensive simulated data points (<25).
The final benchmarking Step~3b consists solely of test data and requires the model trained in prior steps to generalize out-of-distribution to a larger metropolitan region without retraining.
The number of cells varies as listed in \Cref{tab:steps}, resulting in domain width varying from 0.6km to 8km.
The data are not normed to give users more freedom, but an additional file with min-max values, channel names, and physical units is provided for each dataset.
The geographical distribution of the data points of Step~3 and~3b is illustrated in \Cref{app:geography}.

\begin{table}
\centering
\caption{Benchmark steps specifics including number of heat pumps per step, domain sizes in cells, which defines the spatial domain size if multiplied by the cell width ($\approx$2m), dataset sizes (train and test split), and the focus or difficulty of this step.}
\begin{tabular}{r r r r r l}
\toprule
Step & No. heat & Domain size & No. training & No. test & Main difficulty \\
 & pumps & [cells] & samples & samples &   \\
\midrule
1 & 1 & 320$\times$1280 & 883 & 98 & isolated physical sources \\
2 & 2 & 1280$\times$1280 & 334 & 43 & simple interactions \\
3 & 86-2222 & 2560$\times$2560 & 19 & 2 & complex interactions \\
3b & 842 & 3968$\times$3968 & 0 & 1 & out-of-distribution scale-up \\
\bottomrule
\end{tabular}\label{tab:steps}
\end{table}

\paragraph{Input representation}

The input data (\Cref{fig:datasets}, left) comprises static subsurface and heat pump operational parameters. The 2D subsurface fields include aquifer thickness, hydraulic conductivity, Darcy velocities in both dimensions, and the initial hydraulic head. 
Operational parameters include the maximum injection/extraction flow rates, spatially embedded at well locations. 
Injection temperatures are omitted as they are constant across all wells and samples. Additionally, a normalized injection-load time series, shared by all heat pumps, is provided.

\paragraph{Label representation}
The labels include a time series of 2D temperature fields over a 10-year simulation period, with four seasonal snapshots per year; hence, 40 snapshots are available for training.
For benchmarking, only the last four snapshots (\Cref{fig:datasets}, right), i.e., one representative year, are evaluated, as this represents a quasi-steady state and is therefore what city planners need to judge the long-term effects of new heat pumps on the subsurface. 
Hence, the challenge can be modeled as a steady-state or time-series problem.

\subsection{Evaluation metrics}\label{sec:metrics}
The performance is assessed independently for each step through a combination of standard ML metrics in physical units (MAE [°C], RMSE~[°C], maximum error L$_\infty$~[°C]), 
domain-specific metrics ($f_\text{shape}$~[-], $f_\text{focus}$~[-]), and inference cost. Inference cost is roughly approximated by the number of trainable model parameters (see \Cref{tab:architectures}).

The real-world-inspired metric $f_\text{shape}$ judges the misalignment of the plumes, i.e., their plume trajectory through heterogeneous aquifers, through a low-threshold-masking with threshold $\tau=0.1$°C and normalized comparison of label $y$ and prediction $\Tilde{y}$ via
\begin{align*}
f^1_\text{mask}(x) &= 
\begin{cases}
1, & |x-T_{\mathrm{init}}|>\tau,\\
0, & \text{otherwise},
\end{cases}\\
f_\text{seasonal}(x) &= 
\begin{cases}
1, & \sum_{\text{seasons}} f^1_\text{mask}(x) > 0,\\
0, & \text{otherwise},
\end{cases}\\
f_\mathrm{shape}(\Tilde{y}, y)
&=
\frac{\sum_{\text{cells}}
\left|f_\text{seasonal}(y)-f_\text{seasonal}(\Tilde{y})\right|}
{\sum_{\text{cells}}f_\text{seasonal}(y)}
\end{align*}
with the initial groundwater temperature $T_\text{init}$.
It is necessary to sum over all seasons ($f_\text{seasonal}$) to obtain a connected plume, rather than focusing so much on matching seasons.

The second metric  $f_\text{focus}$ focuses on the regions relevant to city planners 
and judging only strong heating/cooling perturbations that are relevant for real-world application with a high-threshold($1$°C)-masked MAE via
\begin{align*}
f^2_\text{mask}(x) &=
\begin{cases}
x-T_{\mathrm{init}}-\tau, & x>T_{\mathrm{init}}+\tau,\\
x-T_{\mathrm{init}}+\tau, & x<T_{\mathrm{init}}-\tau,\\
0, & \text{otherwise},
\end{cases}\\
f_\mathrm{focus}(\Tilde{y}, y)
&=
\frac{\operatorname{MAE}\!\left(
\left|
f^2_\text{mask}(y)-
f^2_\text{mask}(\Tilde{y})
\right|
\right)}
{\operatorname{MAE}\!\left(
\left|
f^2_\text{mask}(y)
\right|
\right)}.
\end{align*}
$f_\mathrm{focus}$, i.e., a normed masked MAE, computes the mean absolute error only for temperature deviations exceeding a threshold $\tau$ from the initial temperature $T_{\mathrm{init}}$, normalized by the mean absolute deviation of the masked ground truth.

\subsection{Evaluation protocol}\label{sec:protocol}
Each step is evaluated separately on \href{https://www.kaggle.com/organizations/sciml-geobench/competitions}{Kaggle}
with a leaderboard reporting the metrics described in \Cref{sec:metrics}, ranking models by a combined metric (\Cref{sec:exp_combo}). 
Labeled training data and test input data are available on \href{https://darus.uni-stuttgart.de/dataverse/heat_pumps_stepwise_benchmarking}{DaRUS}.
For a fair comparison and to avoid overfitting, test labels are hidden. Users apply their models to the test inputs and upload the predictions to Kaggle, where the models are automatically evaluated against the hidden labels.
For privacy reasons, models do not need to be uploaded. For high-ranking submissions, we encourage authors to provide their models to support reproducibility and open science.
\href{https://github.com/JuliaPelzer/Stepwise-Benchmarking-HPs}{A code starter kit} includes the leaderboard metrics and scripts to start working with the data and, in the end, converts predictions into the required upload format for automated evaluation.

%% file: 04_experiments.tex
\section{Experiments}

We test an initial set of architectures against our benchmark by training them on each step individually and comparing their performance (\Cref{sec:protocol}) according to the research questions (\Cref{sec:questions}). 
Through these questions, we systematically evaluate reference implementations of SOTA architectures for their ability to scale to realistic, extremely data-scarce tasks.
Our tests include a reference problem from \cite{pdebench} to show the general feasibility of the models.
In addition to the general models, a problem-specific model is trained to demonstrate the feasibility of the benchmark.

\subsection*{Architectures}\label{sec:architectures} 
We consider different model families to assess how their inductive biases affect performance under these conditions.
The baseline set, see \Cref{tab:architectures}, spans dense-grid CNNs (ConvNeXt UNet, U-Net), neural operators (TFNO, CNO), transformer-based models (scOT), mixtures of the latter (DPOT), and a problem-specific CNN-based baseline (extended LGCNN, \Cref{app:lgcnn}). 
The extended Local-Global CNN (LGCNN, \cite{lgcnn}) is a structure-aware baseline that incorporates domain knowledge to model long-distance interactions. 
All models are trained on the steady-state version of Step~1-3, but could be extended to an autoregressive version.
For U-Net and LGCNN, we reduced the model size for the first two steps to $\approx$ 1~M parameters to reduce computation costs.

\begin{table}[!htbp]
  \centering
  \caption{Evaluated architectures with model type, size, and reference.}\label{tab:architectures}
  \footnotesize
  \setlength{\tabcolsep}{4pt}
  \begin{tabularx}{\textwidth}{@{}l*{7}{X}@{}}
    \toprule
    & TFNO \cite{tfno}
    & ConvNeXt \cite{convnext}
    & CNO \cite{cno}
    & scOT \cite{scot}
    & DPOT \cite{dpot}
    & U-Net \cite{unet}
    & LGCNN \cite{lgcnn}
    \\
    \midrule
    Type
      & Tensorized Fourier neural operator
      & CNN U-Net (The Well)
      & Alias-free convolutional operator
      & SwinV2 operator transformer 
      & AFNO-mixing transformer
      & Classical CNN U-Net
      & Physics-informed hybrid \\
    Parameters
      & 44.8\,M
      & 42.9\,M
      & 45.0\,M
      & 39.9\,M
      & 43.4\,M--45.0\,M
      & 1.1\,M--41.2\,M
      & 1.2\,M--43.7\,M \\
    \bottomrule
  \end{tabularx}
\end{table}

\subsection*{Performance on reference toy problem: shallow water equation (SWE)}
To demonstrate that models are properly set up, we train them on the shallow water equation (SWE) (\cite{pdebench}, \Cref{app:swe}) as a reference problem. 
Exemplary test data points in \Cref{fig:examples} (top row) show that all models perform reasonably well. 
The resulting RMSE values of $3\times10^{-4}$ to $3\times10^{-2}$ are better than or comparable to the paper's reported baselines of $4.5\times10^{-3}$ to $8.6\times10^{-2}$.
See \Cref{app:metrics} for detailed error metric evaluation on the whole test set.

\begin{figure}[!htbp]
    \centering
    \includegraphics[width=\linewidth]{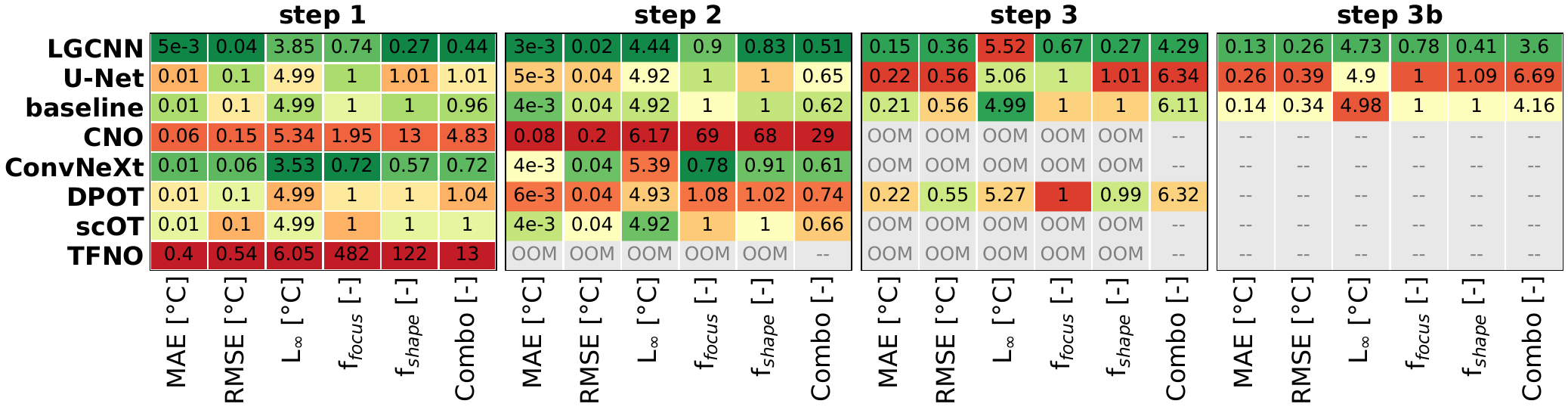} 
    \caption{Evaluation on test split of each dataset for all trained models and an empty-background baseline. Cells are colored via normalization per metric and dataset. "OOM" := no training due to out-of-memory issues.}
    \label{fig:models_metrics}
\end{figure}

\subsection*{Q1:
Can current surrogates learn long-range, single-source heat transport in heterogeneous media? (Step~1)}
\begin{figure}[!htbp]
    \centering
    \includegraphics[width=\linewidth]{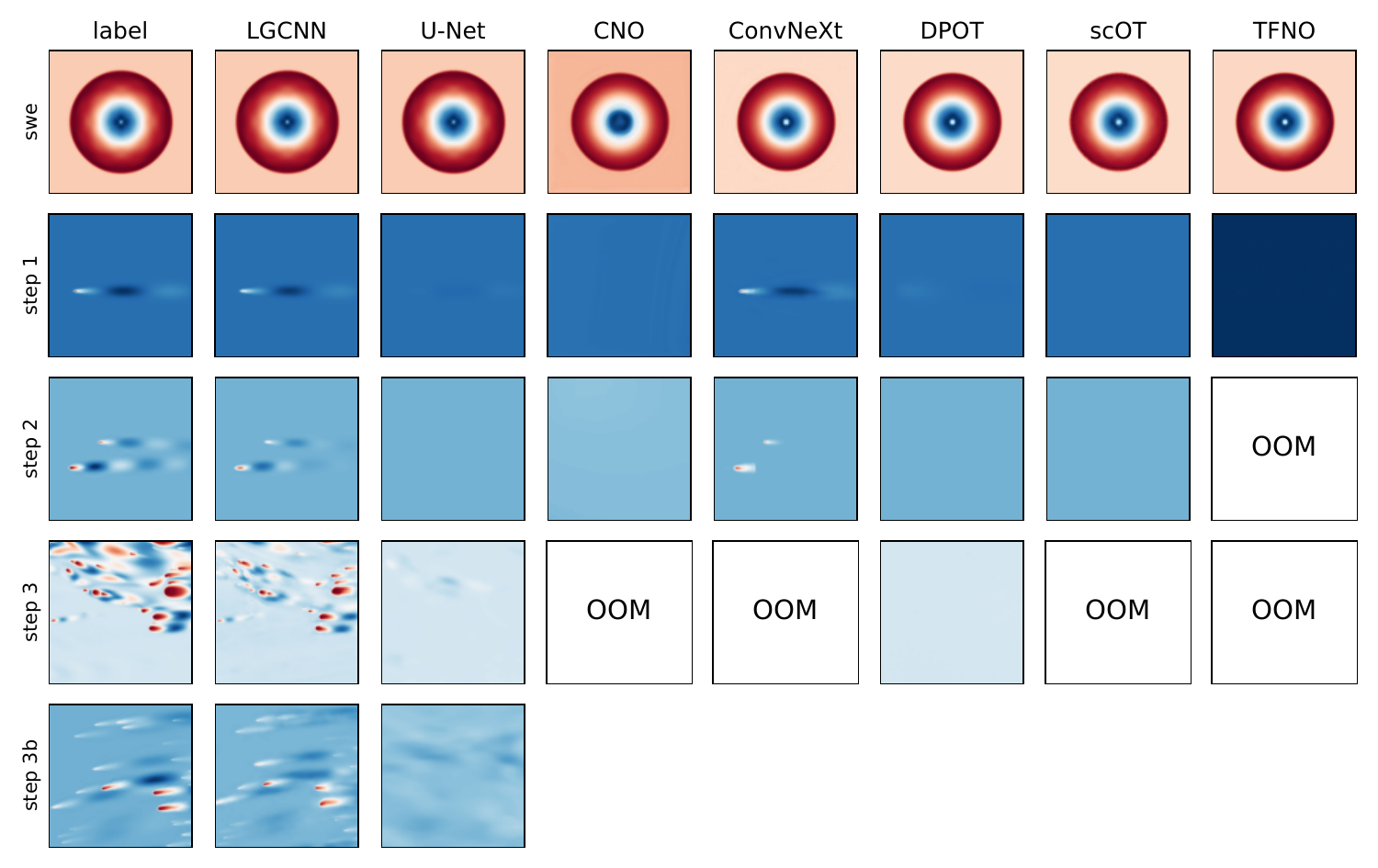}
    \caption{Exemplary predictions and labels of one test data point's first output channel, i.e., the first season of the temperature field: All model-step combinations were attempted. Visualizations cut out around dynamic regions. Additionally, the SWE experiment in the top row. "OOM" indicates that no training could be conducted due to out-of-memory issues on one GPU (\Cref{app:hardware}). All predictions are scaled to the same color range as the label of the respective step.}
    \label{fig:examples}
\end{figure}

Training models on the first step of heterogeneous subsurface parameters, single sources, and a large dataset size, results in the error metrics in \Cref{fig:models_metrics} (left) and exemplary data points in \Cref{fig:examples} (second row).
The images reveal that some models (CNO, scOT, TFNO) predict an empty field, i.e., the constant background temperature. TFNO even predicts a constant value that is too low, resulting in implausible or extreme metrics. 
Only LGCNN and ConvNeXt predict heat plumes at the correct position and with the correct magnitudes. DPOT and U-Net can predict low-magnitude plumes, with U-Net predictions smeared across the observed lateral positions of the plumes.
The error metrics in \Cref{fig:models_metrics} (left) mirror this, with LGCNN and ConvNeXt consistently achieving the best results over all metrics. The other models' metrics are comparable to the empty-background baseline (third row). 

These results indicate that even the single-source setting poses a substantial nonlocal learning problem: despite the large training set and absence of source interactions, several architectures converge to the dominant background solution and fail to reproduce the source-induced perturbation. The ability of LGCNN and ConvNeXt to recover both the location and magnitude of the plume demonstrates that the long-distance relationship can be learned from the provided inputs. The differing behavior of the architectures therefore suggests that their spatial inductive biases play an important role in learning long-range heat transport.

\subsection*{Q2:
How does performance change as interaction complexity increases? (Step~2)}
The number of models predicting empty background fields increases with Step 2: U-Net, CNO, DPOT, and scOT. TFNO runs into memory issues (OOM) during training. ConvNeXt predicts plumes, but with an early, sharp end. LGCNN predicts plumes with a reasonable length but too low magnitude.

The degradation of ConvNeXt from Step 1 to Step 2 suggests that its learned spatial representation does not generalize to a broader range of plume positions and long-range interactions.
Since interactions, domain size, and dataset size change jointly, this degradation cannot be attributed to a single factor. Overall, performance decreases for most models as the benchmark progresses toward more challenging configurations. 

\subsection*{Q3:
Can models generalize to realistic deployment-scale scenarios? (Step~3,~3b)}

In Step~3, all models except LGCNN, U-Net, and DPOT return OOM errors when training on the larger spatial domain.
LGCNN predicts plumes at the correct positions, but with underestimated magnitudes and some smaller, poorly predicted regions, reflected in a high $L_\infty$ error despite relatively low average errors. 
DPOT predicts an empty field, while U-Net produces shadow-like patterns in regions with dense pump placements.
Together with its performance on Step~3b, this suggests that U-Net may rely on spatial patterns learned from the training data rather than consistently deriving plume locations from the input fields.

Models trained on Step~3 were applied to the spatially larger, test-only Step~3b, except for DPOT, which was incompatible with the resolution. Despite never being trained on the larger domain, 
LGCNN successfully predicts plume locations and structures in the significantly larger domain. 
This is likely enabled by local, translation-equivariant convolutions plus a global streamline component. 

In sum, the investigated Step 3b domain can be predicted successfully. Since Steps 3 and 3b contain only two and one test sample, respectively, these results are indicative. 
However, most SOTA methods either collapse to a background temperature prediction or exceed GPU memory limits.

\subsection*{Q4:
Which evaluation metrics best reflect deployment readiness?}\label{sec:exp_combo}

In a real-world application, predicting only the background field would constitute a complete failure, but conventional overall error metrics do not adequately reflect this, as demonstrated by the results in \Cref{fig:models_metrics}. We therefore introduce physics-inspired, problem-specific metrics to better capture plume magnitude and shape. They can attain unrealistically high values for unphysical predictions.

To obtain a rankable, primary metric for a leaderboard, we define a weighted combination of the MAE [°C], Maximum Error [°C], RMSE [°C], $f_{\mathrm{focus}}$ [-], $f_{\mathrm{shape}}$ [-], and number of parameters. The metrics are normalized to an average bad-case performance, represented by scOT on Step 1 through the scaling factors of \{8E1, 2E-1, 1E1, 1E0, 1E0, 2E-8\}, then weighted according to their practical relevance with \{25\%, 5\%, 25\%, 20\%, 20\%, 5\%\}.

The combined metric (\Cref{fig:models_metrics}) ranks the models consistently with their qualitative performance in \Cref{fig:examples}. However, no single threshold clearly separates successful predictions from empty-background or physically nonsensical predictions over all steps.

%% file: 05_conclusion.tex
\section{Conclusion}

This paper introduces a stepwise benchmark for SciML in hydrogeology that progressively increases interaction complexity, spatial extent, and data scarcity. The benchmark reflects the challenges encountered in real applications, where simulations are expensive and therefore training data are limited, and spatial domains can be large.
Our first experiment demonstrates successful model setups on the SWE benchmark from \cite{pdebench}. The successful application of LGCNN to our Step~3b shows that the benchmark tasks are feasible and that generalization to the larger challenge case is possible.

The benchmark shows limitations of the SOTA papers' original implementations of their models under these training recipes and hardware constraints on our data. Several models collapse to the background solution already in the early steps, while most methods encounter out-of-memory errors as the spatial domain increases. Among the tested general models, ConvNeXt performs well on Step~1 and near pumps in Step~2. 
The limited number of models that successfully solve the early steps prevents strong conclusions about the effects of interaction complexity, data scarcity, and spatial extent, as well as about the relative suitability of different model families. 
This shows the added value of such stepwise real-world benchmarks to complement classical PDE-based SciML benchmark suites.
More broadly, the results highlight computational scalability as an important challenge under typical training recipes and hardware for SciML in real applications, where large spatial domains and few expensive simulations for training data are common.

We therefore advocate evaluating SciML methods not only on simplified or small-scale problems, but also on benchmarks that reflect the spatial scale and data constraints of their intended applications. 
In future work, the benchmark will be extended with a broader set of challenges following the same stepwise design, and we hope the community will contribute additional methods and results to establish a broader basis for comparison. 

%% file: appendix.tex
\section{Appendix}

\subsection{Data and code availability}
All training data and trained models are accessible on DaRUS under \href{https://darus.uni-stuttgart.de/dataverse/heat_pumps_stepwise_benchmarking}{Dataverse: Stepwise Benchmarking: Data-Scarce Groundwater Heat Pumps' Modeling}.
The training code bases are publicly available at the \href{https://github.com/JuliaPelzer/Heat-Plume-Prediction/tree/AllIn1/LGCNN/benchmarkingdata}{GitHub repository for U-Net and LGCNN} and the \href{https://github.com/kotserge/benchmarking-heat-pump}{GitHub repository for all other models}.

\subsection{Data generation}\label{app:data_gen}

The subsurface input fields are randomly chosen cut-outs from interpolated borehole measurement maps of the Munich region~\cite{lfu_gepo}, with heat pumps located at existing and potential pump locations, and maximum flow rates randomized within a range that fits the available groundwater body so as not to extract more than is available over time. The background temperature is at a constant, realistic 10°C, and the constant injection temperature difference is 5°C.

The temperature labels are simulated using Feflow~\cite{feflow}, a commercial numerical simulation software for groundwater flow and heat/mass transport, from those inputs on an unstructured grid with a minimum cell width of 30~cm around the wells, and 5-day timesteps for 10~years. 

Variation in the dataset of each step arises from differently located input field cut-outs, resulting in heterogeneous subsurface input fields, and from varying pump locations and flow rates.

After simulation, the data is prepared on structured grids with a cell width of $\approx$~2m and reduced to timesteps of $\approx$~3 months for benchmarking SciML methods.
Simulation runtimes depend on the spatial extent and number of heat sources, ranging from 0.75 to 5~hours on a workstation. 

To include the information of each well's pumping rate, we generate an input field from their 2D embedding by multiplying the one-hot encoding of well locations by the positive or negative pumping rates for injection or extraction wells.

We additionally include an overview file for each step containing min-max values per channel to make it easier to get started, but leave the data unnormalized to give users more freedom to choose.

\subsection{Geographical distribution of the data}\label{app:geography}

\begin{figure}[!htbp]
    \centering
    \includegraphics[width=0.5\linewidth]{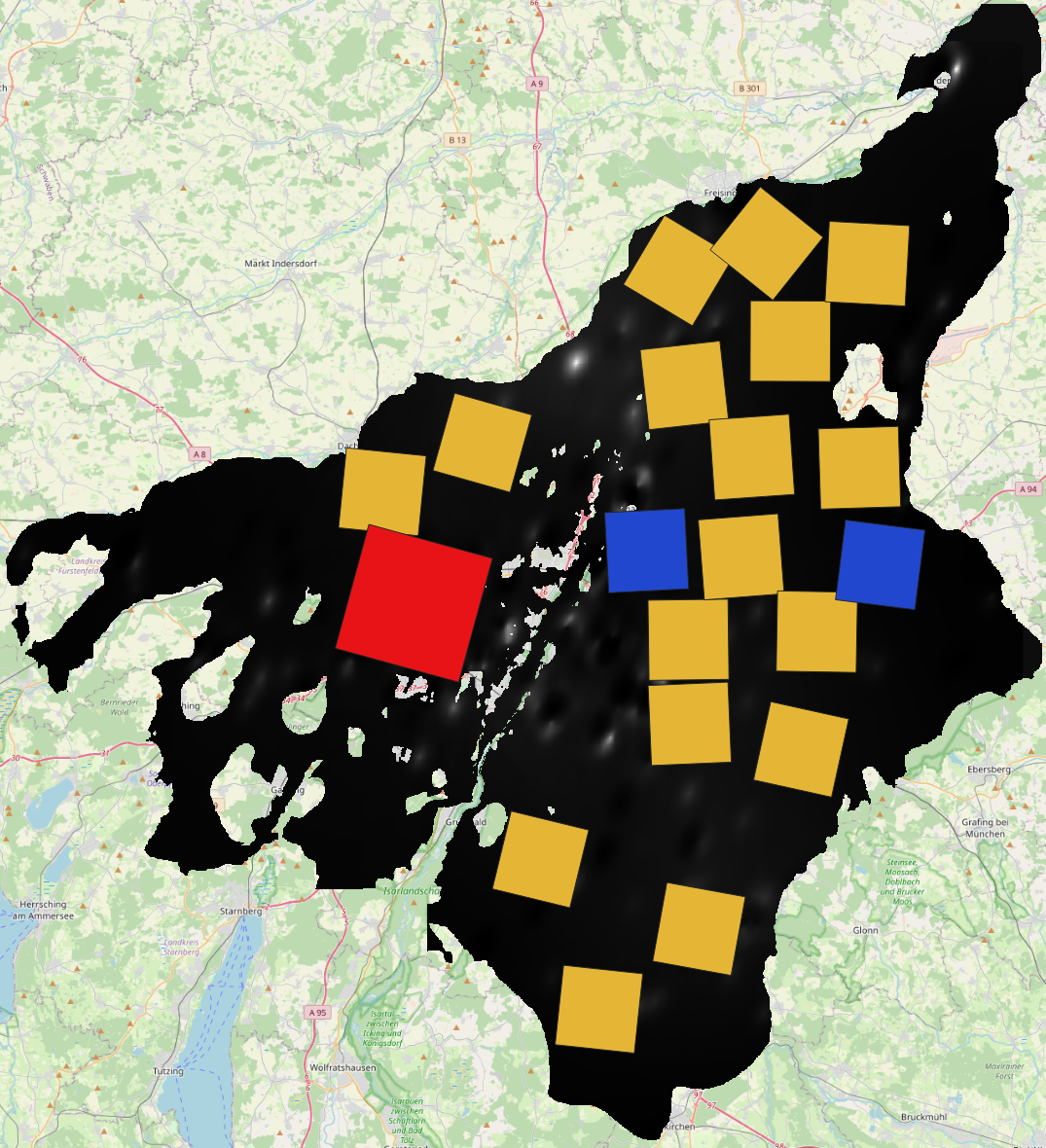}
    \caption{Munich gravel plain with the data point locations marked: training data of Step~3 (yellow), test data of Step~3 (blue), and test data of Step~3b (red). Black: Conductivity map~\cite{lfu_gepo}; street map: \textcopyright{} OpenStreetMap contributors (ODbL, \url{https://www.openstreetmap.org/copyright}).}\label{fig:geographical_splits}
\end{figure}

The subsurface input fields are extracted from different spatial regions of the Munich area. The geographical distribution of training and test samples for Steps 3 and 3b is illustrated in \Cref{fig:geographical_splits}, providing information about their spatial overlap and separation.

\subsection{Models' setup}\label{app:hparams}
Training parameters are listed in \Cref{tab:hparams_general} with additional information about hyperparameter tuning of U-Net and LGCNN in \Cref{tab:hparams_unets}. If not otherwise specified, the hyperparameters proposed in the methods' original papers are used, as linked in the table. 
We use min-max-normalization to (0,1) for all training.
Recipes follow each paper's stated protocol; batch sizes are the published \emph{global} batch sizes, realized by gradient accumulation.
Each training run lasts roughly 48h, with a similar number of trainable parameters (45M) to ensure comparability, except for LGCNN and U-Net of the first steps with $\approx$ 1M parameters.
Any additional information about hyperparameters can be found in the code at \url{https://github.com/JuliaPelzer/Heat-Plume-Prediction/tree/AllIn1/LGCNN/benchmarkingdata} if not below.

\begin{table}[!htbp]
  \centering
  \caption{Architectures and canonical training recipes.}
  \label{tab:hparams_general}
  \footnotesize
  \setlength{\tabcolsep}{4pt}
  \begin{tabularx}{\textwidth}{@{}lLrLL@{}}
    \toprule
    Architecture & Type & Parameters & Canonical training & Notes \\
    \midrule
    TFNO
      & tensorized Fourier neural operator  & 44.8\,M
      & Adam 1e-3 (wd 1e-4), StepLR $\times$0.5 / 100\,ep, relative H1, batch 16, 500\,ep; no input scaling
      & Tucker rank 0.1; internal grid embedding \\
    ConvNeXt UNet
      & CNN U-Net (The Well) & 42.9\,M
      & AdamW 5e-4 (wd 1e-2), warmup-cosine (5\,ep), MSE, batch 16, 200\,ep; z-score
      & lr is their selection for 2D fluids; batch and epochs are our gap-fills \\
    CNO
      & alias-free convolutional operator & 45.0\,M
      & Adam 1e-3 (wd 1e-6), StepLR $\times$0.98 / ep, L1, batch 32, 1000\,ep; min-max
      & vanilla variant; built at the run's grid; the paper's early stopping deliberately not used \\
    scOT
      & hierarchical SwinV2 operator transformer & 39.9\,M
      & AdamW 5e-4 (wd 1e-6), warmup-cosine (20\,ep), relative L1, batch 40, 400\,ep, grad-clip (norm) 5; z-score
      & the paper's from-scratch config, unmodified; early stopping not used \\
    DPOT
      & AFNO-mixing transformer & 43.4\,M
      & AdamW 1e-3, $\beta=(0.9,0.9)$ (wd 1e-6), OneCycle, relative L2, batch 160, 500\,ep; no input scaling
      & denoising noise 5e-4; embed.\ width re-sized per step (1024 $\to$ 800 at Step 2) to hold the budget at depth 12 \\
   U-Net & classical CNN U-Net & 1.1 M - 41.2 M & Adam (wd 0e-0), LR Schedule {0:$1E-3$, 1,000: $5E-4$}, \Cref{tab:hparams_unets}; min-max & \\
    LGCNN 
    & hybrid U-Net: Local Global CNN & 1.2 M - 43.7 M  & Adam (wd 0e-0), LR Schedule {0:$1E-3$, 1,000: $5E-4$}, \Cref{tab:hparams_unets}; min-max & extended (see \Cref{app:lgcnn}) \\
    \bottomrule
  \end{tabularx}
\end{table}

\subsubsection{LGCNN pipeline and adaptations}\label{app:lgcnn}
LGCNN predicts the temperature fields for each step's dataset from interim velocity fields, with adaptations compared to the original paper. The end-velocity fields are only available during training, not during inference (see \href{https://darus.uni-stuttgart.de/dataverse/heat_pumps_stepwise_benchmarking}{data repository}).

The LGCNN pipeline consists of three main parts:
\begin{enumerate}
    \item Prediction of Darcy velocity fields  $\vec{v}_e$ at the end timestep via U-Net
    \item Calculation of 2D-embedded streamline fields $\vec s$ with a numerical IVP-solver
    \item Prediction of four seasonal snapshots of the temperature fields $T$ via U-Net based on all prior in- and outputs
\end{enumerate}

For Steps 1 and 2 of the benchmark, we can skip the first part, as this is meant to inform us how the velocity field is locally disturbed by the pump wells. This is only relevant for the streamline calculation of upstream pumps, since it influences their path. Since in Steps 1 and 2 there is no / just one potential upstream pump, this part can be skipped, and we calculate the streamlines based on the initial velocity fields $\vec{v}_i$. Those are directly in the inputs available and do not require any preprocessing.

The model for Step 3 does require this part. To simplify the learning task for the U-Net in part 1, we learn the residuals of the velocity fields, i.e., the local disturbances around wells on top of the initial velocity fields, and add the initial field (which is an input) after the training. 
Additionally, we preprocess the well positions to include fields that reflect their radii of influence, rather than just a single cell with the flow rate, which gives us two additional inputs.
They are calculated using the analytical point-well solution for Darcy flow $q_i$, the superposition of all wells, and then split into two Cartesian coordinates.
The Darcy flow is defined as $q_i(r) = \frac{Q_i}{2\, \pi\, b(\mathbf{x}_i)\, r}$ with the aquifer thickness $b$ at the well location $\mathbf{x}_i$, the pump rate $Q_i$ and the radial distance $r$.
More details can be found in the implementation in \href{https://github.com/JuliaPelzer/Heat-Plume-Prediction/tree/AllIn1/LGCNN/benchmarkingdata}{the GitHub repository for LGCNN}.

The streamline calculation of~\citep{lgcnn} requires an extension to handle varying injection flow-rates and seasonal data by adding an additional \textit{seasonal streamline} input field for LGCNN's part~3 that embeds the 1D-temperature inflow time-series T(t) (from the inputs of the published datasets) over the simulation period into 2D fields by choosing the streamline values in the 2D space accordingly, i.e., s$_\text{seasonal}$(x,y,t) = T(t).
The varying injection rates are mapped to estimate the lateral plume spread, i.e., the perpendicular offset of the \textit{outer streamlines}, using a linearly fitted regression model: $\text{offset} = \mathrm{max}(0.84 \cdot \sqrt{Q} - 1.32,2)$.

\subsubsection{Hyperparameters of U-Net and LGCNN}
To ensure comparability, the hyperparameters of U-Net are the same as those used by the LGCNN predicting temperatures at the respective step; both models differ only in whether inputs are preprocessed, including streamlines $\vec s$ and end-time velocities $\vec v_e$.

A combination of the LGCNN paper's hyperparameters and a small step-specific hyperparameter search results in the best-performing model of architectural hyperparameters in \Cref{tab:hparams_unets}.
Both learnable parts of LGCNN have the same hyperparameters, except for the depth and skip per direction parameters, where the values for part~3 are listed in \Cref{tab:hparams_unets} and for part~1 in parentheses.

Models were trained on a training:validation split of 80:20 within the training data.
All models except for LGCNN part 1 achieved their lowest validation error during the run time, i.e., within the maximum number of epochs. The model with the best validation loss was stored.

\begin{table*}[!htbp] 
\centering
\caption{Hyperparameters and model configurations used in each step of the benchmark for U-Net and LGCNN's learnable parts.}\label{tab:hparams_unets}
\small
\setlength{\tabcolsep}{5pt}
\renewcommand{\arraystretch}{1.05}
\begin{tabular}{lcc}
\toprule
 &
\textbf{Step 1 and 2} &
\textbf{Step 3}\\
\textbf{Hyperparameter} & & Part 3 (1) \\
\midrule
\multicolumn{3}{l}{\textit{Architecture}} \\
Kernel size
    & 7 & 5 \\
Depth
    & 3 & 6 (4)\\
Initial features
    & 16 & 16 \\
Padding
    & zero-padding & zero-padding\\
Dilation
    & 3 & 1 \\
Normalization
    & GroupNorm & BatchNorm \\
Activation
    & tanh & ReLU \\
\midrule
\multicolumn{3}{l}{\textit{Data loading}} \\
Batch size
    & 8 & 8 \\
Cutouts
    & False & True \\
Box length
    & full & 1280 \\
Skip per direction
    & - & 8 (64) \\
\midrule
\multicolumn{3}{l}{\textit{Training}} \\
Training loss
    & MAE & MSE \\
Validation loss
    & Huber & Huber \\
Max No. epochs
    & 10,000 & 16 (360) \\
\bottomrule
\end{tabular}
\end{table*}

\subsection{Metrics and computation costs}\label{app:metrics}
All metrics measured on the hidden test data are listed in \Cref{tab:benchmark_results,tab:benchmark_results2}.

The resulting computation costs of training and inference are listed in \Cref{tab:compute-cost}. Our definition of the three measured values per dataset and model are:
\begin{itemize}
  \item Memory: peak GPU memory in use during training [GB].
  \item Training: wall-clock training time [h], including validation ($\cdot^\dagger$\, stopped by the 48\,h job limit before reaching the intended epoch budget).
  \item Inference: inference latency [ms] for a single test instance (median over 50 calls after 10 warm-up calls).
\end{itemize}

\begin{table*}[!htbp]
  \centering
  \caption{Computational cost per model on a single NVIDIA A100-SXM4-40GB. 
  Since the streamline calculation is not optimized, it was only timed on a CPU, resulting in times that are not comparable.
}\label{tab:compute-cost}
  \resizebox{\textwidth}{!}{
  \begin{tabular}{l ccc ccc ccc ccc}
    \toprule
    & \multicolumn{3}{c}{Step 1} & \multicolumn{3}{c}{Step 2} & \multicolumn{3}{c}{Step 3} & \multicolumn{3}{c}{PDEBench SWE} \\
    \cmidrule(lr){2-4} \cmidrule(lr){5-7} \cmidrule(lr){8-10} \cmidrule(lr){11-13}
    Model & Memory & Training & Inference & Memory & Training & Inference & Memory & Training & Inference & Memory & Training & Inference \\
    & [GB] & [h] & [ms] & [GB] & [h] & [ms] & [GB] & [h] & [ms] & [GB] & [h] & [ms] \\
    \midrule
    TFNO          & 2.92 & 21.11              &  8.9 &    &         --        &   --  &         --                &                             --       &              --         & 2.03 &  2.64 &  7.4 \\
    ConvNeXt & 3.12 &  6.52              & 13.8 & 32.22 & 10.25              & 142.4 &     --                    &                                --    &                 --      & 0.82 &  2.46 &  7.1 \\
    CNO           & 4.02 & 48$^\dagger$ & 23.7 & 29.78 & 48$^\dagger$ & 434.2 &             --            &          --                          &      --                 & 0.84 & 13.39 &  8.7 \\
    scOT          & 1.87 & 24.33              & 12.6 & 30.45 & 22.00              & 199.2 &         --                &                            --        &       --                & 0.78 & 17.73 & 70.4 \\
    DPOT          & 0.69 & 12.09              &  8.1 &  7.77 & 14.79              & 116.2 & 16.11                   & 4.63                          --     & 219.5                 & 0.80 &  5.79 & 21.8 \\
    U-Net         & 3.95 & 26.33              &  8.9 & 15.78 & 41.16              &  42.4 & 17.25                   & 62.9                  &  75.3                 & 0.08 &  4.23 &  1.6 \\
    LGCNN         & 1.91 & 50.14$^\ast$              &  9.0 &  7.97 & 38.74              &  42.8 & 33.94 & 47.35 & 143.2 & 0.08 &  4.23 &  1.5 \\ 
    LGCNN+Streamlines         & 1.91 & 50.14$^\ast$              &  528 &  7.97 & 38.74              &  2.8s & 33.94 & 47.35 & 33.3min & 0.08 &  4.23 &  1.5 \\
    \bottomrule 
  \end{tabular}  }
  \footnotesize
  $^\ast$ best model found after 19~hours and 3.666~epochs.
\end{table*}

\begin{table*}[!htbp]
\centering
\caption{Benchmark results across all models and datasets, evaluated on the test split. The physical unit for the dataset SWE is not °C. Percentage above threshold (PAT) is a problem-specific metric defined by~\citep{lgcnn}.}\label{tab:benchmark_results}
\footnotesize
\setlength{\tabcolsep}{5pt}
\renewcommand{\arraystretch}{1.05}
\begin{tabular}{llrrrrr}
\toprule
\textbf{Model} & \textbf{Metric} & \textbf{swe} & \textbf{Step 1} & \textbf{Step 2} & \textbf{Step 3} & \textbf{Step 3b} \\
\midrule
\multirow{16}{*}{\textbf{LGCNN}} & MAE  [-] & 9.37e-05 & 0.001 & 3.15e-04 & 0.016 & 0.014 \\
 & MAE  [$^\circ$C] & -- & 0.005 & 0.003 & 0.155 & 0.131 \\
 & MSE  [-] & 2.89e-08 & 1.55e-05 & 6.92e-06 & 0.001 & 0.001 \\
 & MSE  [$^\circ$C$^2$] & -- & 0.001 & 0.001 & 0.133 & 0.069 \\
 & f$_\text{focus}$  [-] & -- & 0.742 & 0.902 & 0.666 & 0.782 \\
 & $L_\infty$  [-] & 0.006 & 0.413 & 0.476 & 0.586 & 0.501 \\
 & $L_\infty$  [$^\circ$C] & -- & 3.849 & 4.439 & 5.525 & 4.725 \\
 & PAT 0.1$^\circ$C  [\%] & -- & 0.785 & 0.331 & 29.085 & 32.817 \\
 & PAT 1.0$^\circ$C  [\%] & -- & 0.026 & 0.009 & 3.192 & 1.387 \\
 & RMSE  [-] & 1.70e-04 & 0.004 & 0.003 & 0.039 & 0.028 \\
 & RMSE  [$^\circ$C] & 3.40e-04 & 0.037 & 0.025 & 0.364 & 0.263 \\
 & f$_\text{shape}$  [-] & -- & 0.274 & 0.829 & 0.275 & 0.414 \\
 & model size [MB] & 4.396 & 4.420 & 4.420 & 157.348 & 157.348 \\
 & No. model parameters & 1,152,433 & 1,158,756 & 1,158,756 & 41,247,716 & 41M \\
\midrule
\multirow{16}{*}{\textbf{U-Net}} & MAE  [-] & 9.37e-05 & 0.002 & 4.85e-04 & 0.023 & 0.028 \\
 & MAE  [$^\circ$C] & -- & 0.015 & 0.005 & 0.223 & 0.260 \\
 & MSE  [-] & 2.89e-08 & 1.20e-04 & 2.03e-05 & 0.003 & 0.002 \\
 & MSE  [$^\circ$C$^2$] & -- & 0.010 & 0.002 & 0.309 & 0.155 \\
 & f$_\text{focus}$  [-] & -- & 1.000 & 1.000 & 1.000 & 1.003 \\
 & $L_\infty$  [-] & 0.006 & 0.534 & 0.528 & 0.528 & 0.531 \\
 & $L_\infty$  [$^\circ$C] & -- & 4.987 & 4.922 & 5.063 & 4.902 \\
 & PAT 0.1$^\circ$C  [\%] & -- & 2.314 & 0.747 & 32.749 & 83.598 \\
 & PAT 1.0$^\circ$C  [\%] & -- & 0.194 & 0.028 & 5.731 & 2.658 \\
 & RMSE  [-] & 1.70e-04 & 0.011 & 0.005 & 0.058 & 0.043 \\
 & RMSE  [$^\circ$C] & 3.40e-04 & 0.102 & 0.042 & 0.556 & 0.394 \\
 & f$_\text{shape}$  [-] & -- & 1.009 & 1.000 & 1.006 & 1.092 \\
 & model size [MB] & 4.396 & 4.411 & 4.411 & 157.343 & 157.343 \\
 & No. model parameters & 1,152,433 & 1,156,404 & 1,156,404 & 41,246,516 & 41M \\
\midrule
\multirow{16}{*}{\textbf{cno}} & MAE  [-] & 0.015 & 0.007 & 0.008 & -- & -- \\
 & MAE  [$^\circ$C] & 0.027 & 0.064 & 0.077 & -- & -- \\
 & MSE  [-] & 0.001 & 2.59e-04 & 4.57e-04 & -- & -- \\
 & MSE  [$^\circ$C$^2$] & 0.003 & 0.023 & 0.040 & -- & -- \\
 & f$_\text{focus}$  [-] & -- & 1.952 & 68.791 & -- & -- \\
 & $L_\infty$  [-] & 0.654 & 0.572 & 0.663 & -- & -- \\
 & $L_\infty$  [$^\circ$C] & 1.141 & 5.341 & 6.173 & -- & -- \\
 & PAT 0.1$^\circ$C  [\%] & -- & 17.867 & 18.501 & -- & -- \\
 & PAT 1.0$^\circ$C  [\%] & -- & 0.203 & 0.895 & -- & -- \\
 & RMSE  [-] & 0.033 & 0.016 & 0.021 & -- & -- \\
 & RMSE  [$^\circ$C] & 0.058 & 0.150 & 0.199 & -- & -- \\
 & f$_\text{shape}$  [-] & -- & 13.450 & 67.819 & -- & -- \\
 & model size [MB] & 171.489 & 171.500 & 171.500 & -- & -- \\
 & No. model parameters & 44,954,846 & 44,957,726 & 44,957,726 & -- & -- \\
\midrule
\end{tabular}
\end{table*}

\begin{table*}[!htbp]
\centering
\caption{Benchmark results across all models and datasets, evaluated on the test split (continued).}\label{tab:benchmark_results2}
\footnotesize
\setlength{\tabcolsep}{5pt}
\renewcommand{\arraystretch}{1.05}
\begin{tabular}{llrrrrr}
\toprule
\textbf{Model} & \textbf{Metric} & \textbf{swe} & \textbf{Step 1} & \textbf{Step 2} & \textbf{Step 3} & \textbf{Step 3b} \\
\midrule
\multirow{16}{*}{\textbf{convnext}} & MAE  [-] & 0.001 & 0.001 & 4.49e-04 & -- & -- \\
 & MAE  [$^\circ$C] & 0.001 & 0.011 & 0.004 & -- & -- \\
 & MSE  [-] & 2.39e-06 & 4.83e-05 & 1.64e-05 & -- & -- \\
 & MSE  [$^\circ$C$^2$] & 7.27e-06 & 0.004 & 0.001 & -- & -- \\
 & f$_\text{focus}$  [-] & -- & 0.720 & 0.780 & -- & -- \\
 & $L_\infty$  [-] & 0.051 & 0.378 & 0.578 & -- & -- \\
 & $L_\infty$  [$^\circ$C] & 0.089 & 3.531 & 5.390 & -- & -- \\
 & PAT 0.1$^\circ$C  [\%] & -- & 1.945 & 0.738 & -- & -- \\
 & PAT 1.0$^\circ$C  [\%] & -- & 0.083 & 0.024 & -- & -- \\
 & RMSE  [-] & 0.002 & 0.007 & 0.004 & -- & -- \\
 & RMSE  [$^\circ$C] & 0.003 & 0.065 & 0.038 & -- & -- \\
 & f$_\text{shape}$  [-] & -- & 0.571 & 0.908 & -- & -- \\
 & model size [MB] & 163.674 & 163.685 & 163.685 & -- & -- \\
 & No. model parameters & 42,906,052 & 42,908,932 & 42,908,932 & -- & -- \\
\midrule
\multirow{16}{*}{\textbf{dpot}} & MAE  [-] & 0.001 & 0.002 & 0.001 & 0.023 & -- \\
 & MAE  [$^\circ$C] & 0.001 & 0.014 & 0.006 & 0.222 & -- \\
 & MSE  [-] & 1.06e-06 & 1.21e-04 & 2.05e-05 & 0.003 & -- \\
 & MSE  [$^\circ$C$^2$] & 3.22e-06 & 0.011 & 0.002 & 0.305 & -- \\
 & f$_\text{focus}$  [-] & -- & 1.000 & 1.082 & 1.000 & -- \\
 & $L_\infty$  [-] & 0.026 & 0.535 & 0.529 & 0.549 & -- \\
 & $L_\infty$  [$^\circ$C] & 0.045 & 4.988 & 4.932 & 5.270 & -- \\
 & PAT 0.1$^\circ$C  [\%] & -- & 2.411 & 0.751 & 31.226 & -- \\
 & PAT 1.0$^\circ$C  [\%] & -- & 0.195 & 0.028 & 5.691 & -- \\
 & RMSE  [-] & 0.001 & 0.011 & 0.005 & 0.058 & -- \\
 & RMSE  [$^\circ$C] & 0.002 & 0.103 & 0.042 & 0.552 & -- \\
 & f$_\text{shape}$  [-] & -- & 1.001 & 1.019 & 0.991 & -- \\
 & model size [MB] & 168.476 & 165.707 & 165.511 & 171.879 & -- \\
 & No. model parameters & 44,165,096 & 43,439,016 & 43,387,816 & 45,056,936 & -- \\
\midrule
\multirow{16}{*}{\textbf{scot}} & MAE  [-] & 0.001 & 0.001 & 3.76e-04 & -- & -- \\
 & MAE  [$^\circ$C] & 0.001 & 0.013 & 0.004 & -- & -- \\
 & MSE  [-] & 3.10e-06 & 1.22e-04 & 2.03e-05 & -- & -- \\
 & MSE  [$^\circ$C$^2$] & 9.43e-06 & 0.011 & 0.002 & -- & -- \\
 & f$_\text{focus}$  [-] & -- & 1.000 & 1.000 & -- & -- \\
 & $L_\infty$  [-] & 0.087 & 0.534 & 0.528 & -- & -- \\
 & $L_\infty$  [$^\circ$C] & 0.152 & 4.985 & 4.921 & -- & -- \\
 & PAT 0.1$^\circ$C  [\%] & -- & 2.431 & 0.747 & -- & -- \\
 & PAT 1.0$^\circ$C  [\%] & -- & 0.197 & 0.028 & -- & -- \\
 & RMSE  [-] & 0.002 & 0.011 & 0.005 & -- & -- \\
 & RMSE  [$^\circ$C] & 0.003 & 0.103 & 0.042 & -- & -- \\
 & f$_\text{shape}$  [-] & -- & 1.000 & 1.000 & -- & -- \\
 & model size [MB] & 152.013 & 152.027 & 152.027 & -- & -- \\
 & No. model parameters & 39,849,236 & 39,853,076 & 39,853,076 & -- & -- \\
\midrule
\multirow{16}{*}{\textbf{tfno}} & MAE  [-] & 1.90e-04 & 0.043 & -- & -- & -- \\
 & MAE  [$^\circ$C] & 3.31e-04 & 0.398 & -- & -- & -- \\
 & MSE  [-] & 7.93e-08 & 0.003 & -- & -- & -- \\
 & MSE  [$^\circ$C$^2$] & 2.41e-07 & 0.296 & -- & -- & -- \\
 & f$_\text{focus}$  [-] & -- & 481.520 & -- & -- & -- \\
 & $L_\infty$  [-] & 0.004 & 0.648 & -- & -- & -- \\
 & $L_\infty$  [$^\circ$C] & 0.007 & 6.048 & -- & -- & -- \\
 & PAT 0.1$^\circ$C  [\%] & -- & 79.650 & -- & -- & -- \\
 & PAT 1.0$^\circ$C  [\%] & -- & 7.238 & -- & -- & -- \\
 & RMSE  [-] & 2.82e-04 & 0.058 & -- & -- & -- \\
 & RMSE  [$^\circ$C] & 4.91e-04 & 0.544 & -- & -- & -- \\
 & f$_\text{shape}$  [-] & -- & 122.017 & -- & -- & -- \\
 & model size [MB] & 340.044 & 340.050 & -- & -- & -- \\
 & No. model parameters & 44,758,948 & 44,760,708 & -- & -- & -- \\
\bottomrule
\end{tabular}
\end{table*}

\subsection{Hardware and software}\label{app:hardware}
All training and evaluation were performed on a single NVIDIA A100-SXM4 GPU with 40GB VRAM. The streamline calculation uses an AMD EPYC 7763 (single-threaded) CPU.

Simulations via Feflow were done on a AMD Ryzen Threadripper PRO 5995WX on up to 8 kernels in parallel.

As software, we used PyTorch 2.12.1 with CUDA 13.0 acceleration and Python 3.12.3 for training U-Net and LGCNN. 
The base packages for training the other models include the use of PyTorch 2.13.0, Lightning 2.6.5, with CUDA 12.4 acceleration, Python 3.12.3. The exact list of packages and corresponding versions, including the architectures, can be found at \url{https://github.com/JuliaPelzer/Heat-Plume-Prediction/tree/AllIn1/LGCNN/benchmarkingdata} and \url{https://github.com/kotserge/benchmarking-heat-pump}.

\subsection{Shallow water equation (SWE) dataset}\label{app:swe}
The dataset consists of 1,000 data points, each with one input (initial timestep) and one label (last timestep), on a 128 $\times$ 128 cell grid.

%% file: lib.bib
@book{feflow,
  title     = {FEFLOW: Finite Element Modeling of Flow, Mass and Heat Transport in Porous and Fractured Media},
  author    = {Diersch, Hans-J{\"o}rg G},
  year      = {2013},
  publisher = {Springer Science \& Business Media}
}

@misc{lfu_gepo,
  author       = {{Bayerisches Landesamt für Umwelt}},
  title        = {Project GePo},
  year         = {2026},
  howpublished = {\url{https://www.lfu.bayern.de/geologie/gepo/index.htm}},
  note         = {Accessed: 2026-06-24}
}

@article{pdebench,
  title   = {PDEBench: An Extensive Benchmark for Scientific Machine Learning},
  author  = {Takamoto, Makoto and Praditia, Timothy and Leiteritz, Raphael and MacKinlay, Dan and Alesiani, Francesco and Pflueger, Dirk and Niepert, Mathias},
  journal = {NeurIPS Datasets and Benchmarks Track},
  year    = {2022},
  note    = {arXiv:2210.07182}
}

@article{unet,
  title   = {U-Net: Convolutional Networks for Biomedical Image Segmentation},
  author  = {Ronneberger, Olaf and Fischer, Philipp and Brox, Thomas},
  journal = {Medical Image Computing and Computer-Assisted Intervention},
  year    = {2015},
  pages   = {234--241}
}

@article{lgcnn,
  title   = {Resolving Extreme Data Scarcity by Explicit Physics Integration: An Application to Groundwater Heat Transport},
  author  = {Pelzer, Julia and Verburg, Corn{\'e} and Heinlein, Alexander and Schulte, Miriam},
  journal = {arXiv preprint arXiv:2507.06062},
  year    = {2025}
}

@article{tfno,
  title={Multi-grid tensorized fourier neural operator for high-resolution pdes},
  author={Kossaifi, Jean and Kovachki, Nikola and Azizzadenesheli, Kamyar and Anandkumar, Anima},
  journal={arXiv preprint arXiv:2310.00120},
  year={2023}
}

@inproceedings{convnext,
  title={A convnet for the 2020s},
  author={Liu, Zhuang and Mao, Hanzi and Wu, Chao-Yuan and Feichtenhofer, Christoph and Darrell, Trevor and Xie, Saining},
  booktitle={2022 IEEE/CVF conference on computer vision and pattern recognition (CVPR)},
  pages={11966--11976},
  year={2022},
  organization={IEEE}
}

@article{cno,
  title={Convolutional neural operators for robust and accurate learning of pdes},
  author={Raonic, Bogdan and Molinaro, Roberto and De Ryck, Tim and Rohner, Tobias and Bartolucci, Francesca and Alaifari, Rima and Mishra, Siddhartha and De B{\'e}zenac, Emmanuel},
  journal={Advances in Neural Information Processing Systems},
  volume={36},
  pages={77187--77200},
  year={2023}
}

@article{scot,
  title={Poseidon: Efficient foundation models for pdes},
  author={Herde, Maximilian and Raoni{\'c}, Bogdan and Rohner, Tobias and K{\"a}ppeli, Roger and Molinaro, Roberto and De Bezenac, Emmanuel and Mishra, Siddhartha},
  journal={Advances in Neural Information Processing Systems},
  volume={37},
  pages={72525--72624},
  year={2024}
}

@article{dpot,
  title={Dpot: Auto-regressive denoising operator transformer for large-scale pde pre-training},
  author={Hao, Zhongkai and Su, Chang and Liu, Songming and Berner, Julius and Ying, Chengyang and Su, Hang and Anandkumar, Anima and Song, Jian and Zhu, Jun},
  journal={arXiv preprint arXiv:2403.03542},
  year={2024}
}

@article{davis23,
  title={Deep learning based surrogate modeling for thermal plume prediction of groundwater heat pumps},
  author={Davis, Kyle and Leiteritz, Raphael and Pfl{\"u}ger, Dirk and Schulte, Miriam},
  journal={arXiv preprint arXiv:2302.08199},
  year={2023}
}

@article{leiteritz22,
  title={A Deep Learning Approach for Thermal Plume Prediction of Groundwater Heat Pumps},
  author={Leiteritz, Raphael and Davis, Kyle and Schulte, Miriam and Pfl{\"u}ger, Dirk},
  journal={arXiv preprint arXiv:2203.14961},
  year={2022}
}

@article{pelzer24,
  title={Efficient two-stage modeling of heat plume interactions of geothermal heat pumps in shallow aquifers using convolutional neural networks},
  author={Pelzer, Julia and Schulte, Miriam},
  journal={Geoenergy Science and Engineering},
  volume={237},
  pages={212788},
  year={2024},
  publisher={Elsevier}
}

@inproceedings{
ohana2024the,
title={The Well: a Large-Scale Collection of Diverse Physics Simulations for Machine Learning},
author={Ruben Ohana and Michael McCabe and Lucas Thibaut Meyer and Rudy Morel and Fruzsina Julia Agocs and Miguel Beneitez and Marsha Berger and Blakesley Burkhart and Stuart B. Dalziel and Drummond Buschman Fielding and Daniel Fortunato and Jared A. Goldberg and Keiya Hirashima and Yan-Fei Jiang and Rich Kerswell and Suryanarayana Maddu and Jonah M. Miller and Payel Mukhopadhyay and Stefan S. Nixon and Jeff Shen and Romain Watteaux and Bruno R{\'e}galdo-Saint Blancard and Fran{\c{c}}ois Rozet and Liam Holden Parker and Miles Cranmer and Shirley Ho},
booktitle={The Thirty-eight Conference on Neural Information Processing Systems Datasets and Benchmarks Track},
year={2024},
url={https://openreview.net/forum?id=00Sx577BT3}
}

@article{gupta2022pdearena,
  title   = {Towards Multi-spatiotemporal-scale Generalized {PDE} Modeling},
  author  = {Gupta, Jayesh K. and Brandstetter, Johannes},
  journal = {arXiv preprint arXiv:2209.15616},
  year    = {2022}
}

@article{koehler2024apebench,
  title={Apebench: A benchmark for autoregressive neural emulators of pdes},
  author={Koehler, Felix and Niedermayr, Simon and Westermann, R{\"u}diger and Thuerey, Nils},
  journal={Advances in Neural Information Processing Systems},
  volume={37},
  pages={120252--120310},
  year={2024}
}

@inproceedings{bonnet2022airfrans,
 author = {Bonnet, Florent and Mazari, Jocelyn and Cinnella, Paola and Gallinari, Patrick},
 booktitle = {Advances in Neural Information Processing Systems},
 doi = {10.52202/068431-1705},
 editor = {S. Koyejo and S. Mohamed and A. Agarwal and D. Belgrave and K. Cho and A. Oh},
 pages = {23463--23478},
 publisher = {Curran Associates, Inc.},
 title = {AirfRANS: High Fidelity Computational Fluid Dynamics Dataset for Approximating Reynolds-Averaged Navier\textendash Stokes Solutions},
 url = {https://proceedings.neurips.cc/paper_files/paper/2022/file/94ab7b23a345f93333eac8748a66c763-Paper-Datasets_and_Benchmarks.pdf},
 volume = {35},
 year = {2022}
}

@article{toshev2024lagrangebench,
  title={Lagrangebench: A lagrangian fluid mechanics benchmarking suite},
  author={Toshev, Artur and Galletti, Gianluca and Fritz, Fabian and Adami, Stefan and Adams, Nikolaus},
  journal={Advances in Neural Information Processing Systems},
  volume={36},
  year={2024}
}

@article{dunn2020benchmarking,
  title={Benchmarking materials property prediction methods: the Matbench test set and Automatminer reference algorithm},
  author={Dunn, Alexander and Wang, Qi and Ganose, Alex and Dopp, Daniel and Jain, Anubhav},
  journal={npj Computational Materials},
  volume={6},
  number={1},
  pages={138},
  year={2020},
  publisher={Nature Publishing Group UK London}
}

@article{dai2026tide,
  title={TIDE: A Physically Diverse 3D Turbulence Benchmark Dataset for Advancing Scientific Machine Learning},
  author={Dai, Yilong and Sun, Yiming and Chen, Yiheng and Chen, Shengyu and Givi, Peyman and Jia, Xiaowei and Yu, Runlong},
  journal={arXiv preprint arXiv:2608.04222},
  year={2026}
}
